\RequirePackage{iftex}
\ifXeTeX
  \DeclareFontFamily{TU}{ptm}{}
  \DeclareFontShape{TU}{ptm}{m}{n}{<->"[texgyretermes-regular.otf]:mapping=tex-text;"}{}
  \DeclareFontShape{TU}{ptm}{m}{it}{<->"[texgyretermes-italic.otf]:mapping=tex-text;"}{}
  \DeclareFontShape{TU}{ptm}{bx}{n}{<->"[texgyretermes-bold.otf]:mapping=tex-text;"}{}
  \DeclareFontShape{TU}{ptm}{bx}{it}{<->"[texgyretermes-bolditalic.otf]:mapping=tex-text;"}{}
\fi
\documentclass[10pt,journal,letterpaper]{IEEEtran}
\ifPDFTeX
  \usepackage[T1]{fontenc}
  \usepackage{tgtermes}
\else
  \usepackage{fontspec}
\fi
\usepackage{amsmath,amssymb,graphicx,tabularx,booktabs}
\makeatletter
\def\subparagraph{\@startsection{subparagraph}{5}{0pt}{3pt}{-1em}{\normalfont\bfseries}}
\makeatother
\usepackage{titlesec,fancyhdr,xcolor}
\usepackage[unicode,hidelinks]{hyperref}
\hypersetup{
  pdftitle={VineVision: Mobile Multi-Camera Crop Monitoring for Mid-Size Greenhouse Tomato Production},
  pdfauthor={Ayush Shah, Kayen Mehta, Deen Parak, Shushawn Saha, Yousuf Zia},
  pdfkeywords={Yield forecasting, computer vision, precision agriculture, greenhouse automation, depth sensing},
  bookmarksnumbered=true,pdfdisplaydoctitle=true}
\newcommand{\bodytype}{\normalfont\fontsize{10}{12.4}\selectfont}
\newcommand{\smalltype}{\normalfont\fontsize{9}{11.2}\selectfont}
\newcommand{\diagramtype}{\normalfont\fontsize{7.25}{8.7}\selectfont}
\newcommand{\sectiontype}{\normalfont\fontsize{12}{14.5}\selectfont\bfseries}
\newcommand{\subsectiontype}{\bodytype\bfseries}

\renewcommand{\thesection}{\arabic{section}}
\renewcommand{\thesubsection}{\thesection.\arabic{subsection}}
\titleformat{\section}{\sectiontype\raggedright}{\thesection}{.6em}{}
\titleformat{\subsection}{\subsectiontype\raggedright}{\thesubsection}{.6em}{}
\titlespacing*{\section}{0pt}{12pt plus 2pt minus 2pt}{4pt}
\titlespacing*{\subsection}{0pt}{9pt plus 1pt minus 1pt}{3pt}
\newcolumntype{L}{>{\raggedright\arraybackslash}X}
\newcommand{\apiPath}[1]{\textit{#1}}
\newcommand{\lead}[1]{\noindent\textit{#1} -- }
\newcommand{\tabhead}[1]{\textbf{#1}}
\newcommand{\tabletitle}[1]{%
  \refstepcounter{table}%
  {\smalltype\textbf{Table~\thetable.}\enspace #1\par}\vspace{4pt}}
\makeatletter
\long\def\@makecaption#1#2{\vspace{5pt}%
  \begingroup\smalltype\raggedright
  \noindent\textbf{Figure~\thefigure.}\enspace #2\par\endgroup}
\makeatother
\begin{document}
\bodytype
\setlength{\parskip}{2.1pt plus .3pt}
\setlength{\parindent}{1em}
\twocolumn[{%
  \begin{minipage}{\textwidth}
  \bodytype
  \centering
  \vspace*{-11.4pt}
  {\fontsize{21}{24}\selectfont\bfseries
    VineVision: Mobile Multi-Camera Crop Monitoring\\
    for Mid-Size Greenhouse Tomato Production\par}
  \vspace{9pt}
  {\fontsize{12}{14.5}\selectfont Ayush Shah, Kayen Mehta, Deen Parak, Shushawn Saha, Yousuf Zia\par}
  \vspace{3pt}
  {\bodytype Department of Systems Design Engineering, University of Waterloo, Waterloo, Ontario, Canada\par}
  \vspace{11pt}
  \begin{minipage}{.93\linewidth}
  \bodytype
  \textbf{Abstract}~--~Ontario accounted for 63.9\% of Canada's greenhouse area in 2024, yet tomato growers in the province still rely in part on manual fruit counts to forecast yield.
For a mid-size greenhouse producing 600,000~kg of tomatoes per season, a 10\% forecast error corresponds to 60,000~kg of fruit worth CAD~120,000 at an assumed price of CAD~2/kg.
We developed VineVision, a mobile crop monitoring system for mid-size greenhouses that combines one RGB-D camera with three RGB cameras on a cart-mounted mast.
Two object detectors classify tomatoes by ripeness and flowers by developmental stage.
We estimate individual fruit mass by combining tomato outlines with depth measurements from the centre camera and modelling each fruit as a sphere.
In a preliminary study of two plants with five scenes per layout, the angled four-camera array achieved 85\% fruit detection recall, compared with 79\% for four vertically stacked cameras and 71\% for the centre camera alone.
On the validation sets, mean average precision at an intersection-over-union threshold of 0.50 was 91.93\% for fruit ripeness and 90.20\% for flower stage.
Estimated mass was within 5\% of measured mass for 27 of 30 tomatoes (90\%).
VineVision integrates these measurements into row-level crop summaries without requiring permanent modifications to the greenhouse.\par
  \vspace{5pt}
  \par
  \end{minipage}\par
  \vspace{14pt}
  \end{minipage}
}]
\thispagestyle{empty}
\bodytype

\section{Introduction}\label{sec:introduction}

Modern greenhouse agriculture enables year-round, high-value crop production in tightly controlled environments.
Canadian greenhouses produced 294 million kilograms of tomatoes in 2022~\cite{statcan-tomatoes}.
Ontario leads this sector in Canada, accounting for 63.9\% of the country's total greenhouse area in 2024, when national greenhouse sales reached \$5.0 billion~\cite{statcan-greenhouses}.

Despite this scale, yield forecasting still relies in part on manual crop counts and historical harvest data.
In a 2023 survey of North American greenhouse growers, most tomato operations required yield forecasts three to twelve weeks before harvest.
Three weeks before harvest, 40\% of tomato growers surveyed reported forecast accuracy of 80--89\%, while another 40\% reported accuracy below 80\%~\cite{cea}.

For a \mbox{mid-size} Canadian greenhouse operation producing 600,000~kg per season, a forecasting error of 10--20\% would correspond to 60,000--120,000~kg of tomatoes.
At an assumed wholesale price of CAD~2 per kilogram, a 10\% error would represent CAD~120,000 in produce.
Growers may absorb this uncertainty by overproducing, distributors may face unreliable supply commitments, and consumers may experience inconsistent pricing.

Through grower consultations and greenhouse visits, we identified the measurements used to estimate yield weeks before harvest.
One Ontario grower described using historical harvest and packing records, manual fruit counts, weather patterns and flowering rates.
At this operation, approximately eight weeks elapsed between flowering and harvest.

Existing automated solutions, such as IUNU's LUNA AI platform, include a rail-based system with aluminium rails installed at the greenhouse truss level and a trolley-mounted system for vine crops~\cite{luna}.
Academic research has demonstrated the use of multiple RGB-D cameras to measure tomato height and width under simulated leaf occlusion~\cite{kweon}.
For \mbox{mid-size} operations, the challenge is to obtain these measurements without requiring custom greenhouse modifications.

VineVision addresses this gap by applying multi-camera computer vision with a single depth sensor in a mobile, low-infrastructure form factor suited to the operational realities of Ontario's greenhouse sector.
The camera system consists of three off-the-shelf Raspberry Pi Camera Module 3 units for RGB image capture and one off-the-shelf Intel RealSense D435 for depth sensing.

This study makes three contributions.\nopagebreak[4]

\begin{enumerate}\setlength{\itemsep}{1pt}
  \item We describe a cart-mounted sensing system that combines one colour and depth (RGB-D) camera with three colour cameras to observe tomato plants from multiple angles.
  \item We compare fruit detection recall for a single centre camera, four vertically stacked cameras and an angled four-camera array in preliminary occlusion tests.
  \item We integrate tomato ripeness and flower stage detection with depth-based mass estimation and evaluate individual mass estimates against measurements of 30 tomatoes.
\end{enumerate}

\section[Problem Formulation and Research Objectives]{Problem Formulation and\\ Research Objectives}\label{sec:objectives}

For a \mbox{mid-size} Canadian greenhouse operation, uncertainty in the harvest estimate affects packaging orders, labour scheduling and storage.
One grower described using row estimates to order cartons and labels for 5~kg packs and to reserve cooler space.
Two rows with similar counts of ripe fruit may require different numbers of cartons if the tomatoes differ in size.

\twocolumn[{%
\begin{minipage}{\textwidth}
\bodytype
\begin{minipage}[t]{\dimexpr(\textwidth-\columnsep)/2\relax}
\bodytype
VineVision was developed to support automated yield forecasts weeks before harvest without requiring custom greenhouse modifications.
The intended users are growers in \mbox{mid-size} Ontario tomato greenhouses, whose harvest decisions also affect distributors and retailers.
The longer-term objective is to reduce forecast error below 10\% by tracking fruit count, growth stage and ripeness.

\end{minipage}\hfill
\begin{minipage}[t]{\dimexpr(\textwidth-\columnsep)/2\relax}
\bodytype
Testing this target requires paired observations and harvest records~\cite{lee,salazar}.

The present study addresses three questions. \emph{How does fruit recall vary with camera arrangement? How well do the detectors distinguish ripeness and flower stages on their validation sets? How closely do depth-based mass estimates agree with individual tomato weights?}
\end{minipage}

\section{System Architecture and Methodology}\label{sec:methods}
\begingroup
\expandafter\def\csname @captype\endcsname{figure}
\centering
\includegraphics[width=\linewidth]{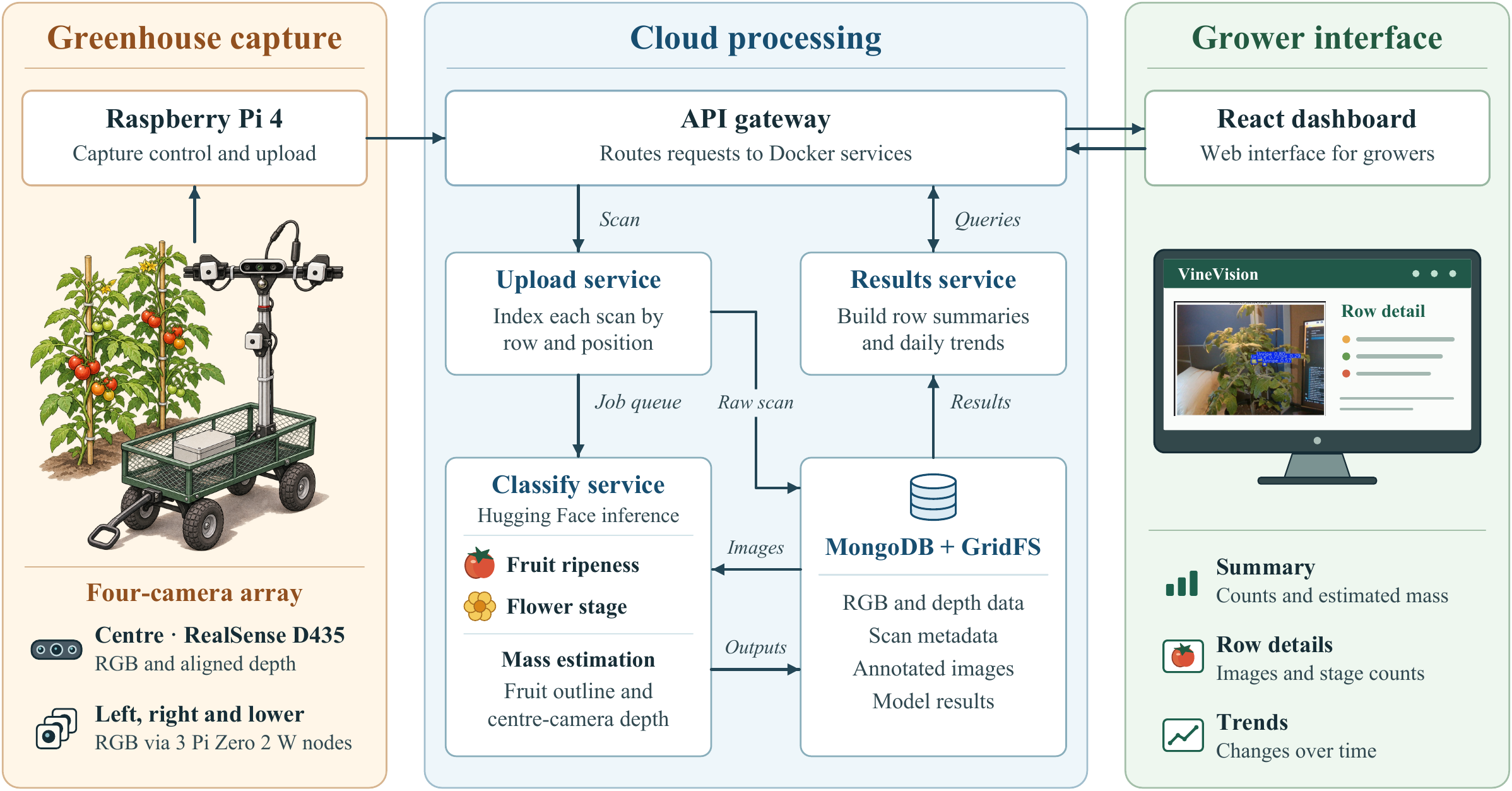}\par
\caption{VineVision system architecture, from four-camera capture through cloud processing to the grower dashboard.}
\label{fig:system-architecture}
\endgroup
\vspace{7pt}
\end{minipage}
}]
\bodytype
\noindent
We used grower interviews and quality function deployment (QFD) to translate user needs into engineering specifications.
Weighted decision matrices guided the selection of design concepts for the initial prototype.
Changes in operational requirements, field observations and iterative testing informed revisions across the hardware, mechanical, machine learning, and software platform subsystems.

\subsection{Hardware Design}

Hardware design was guided by five requirements: no greenhouse infrastructure modification, sensing capability for fruit detection and sizing, affordability for \mbox{mid-size} growers, reliable operation in a humid environment, and compatibility with a mobile single-operator workflow (Table~\ref{tab:hardware}).

\begin{figure*}[!t]
  \centering
  \input{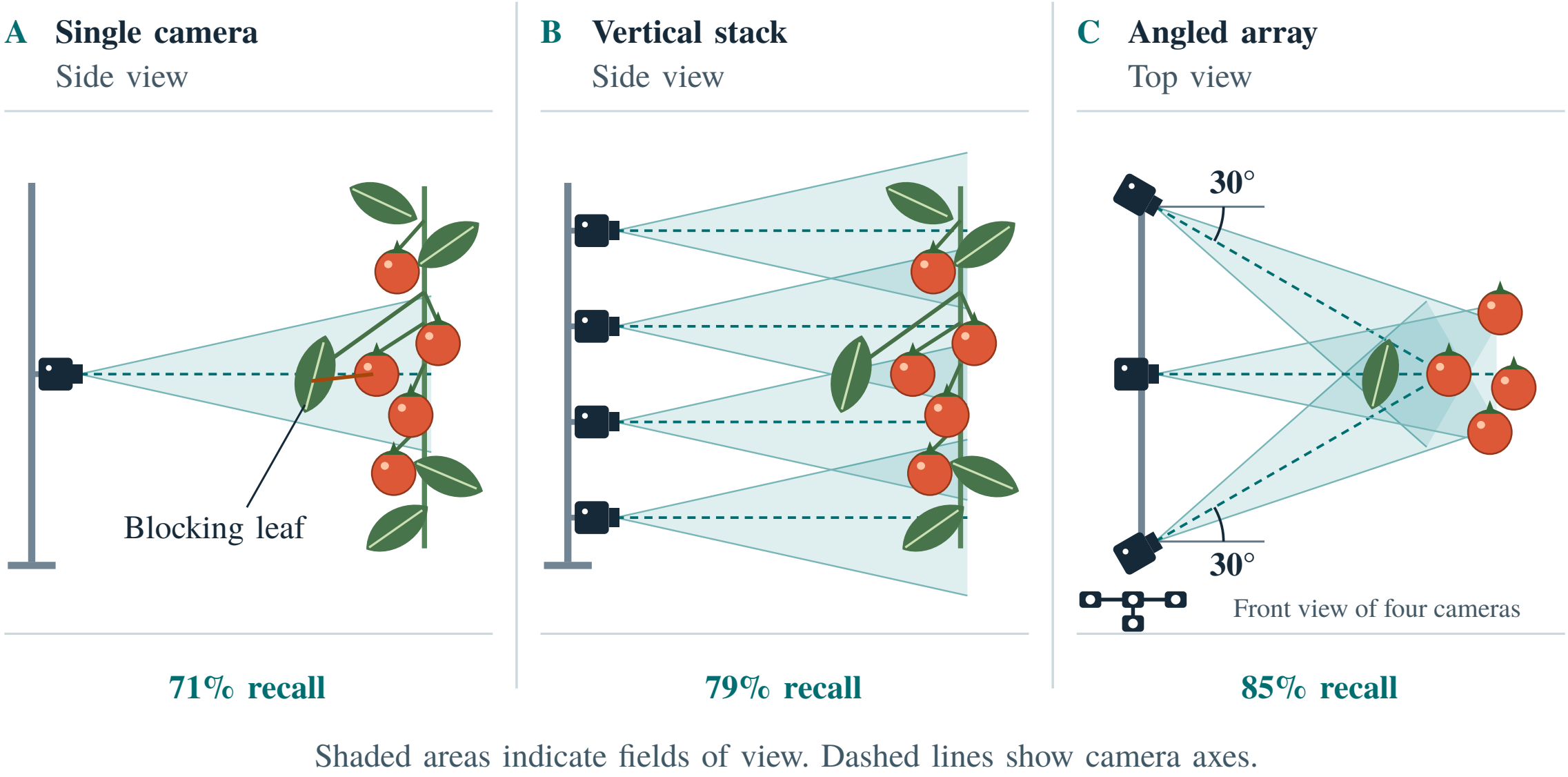}
  \caption{Camera layouts and preliminary recall. A and B show side views. C shows the angled array from above, with the lower camera in the inset.}
  \label{fig:layouts}
\end{figure*}

\lead{Sensing architecture and camera arrangement}The final sensing stack combined one Intel RealSense D435 with three Raspberry Pi Camera Module 3 units.
For the auxiliary views, we compared Raspberry Pi cameras with USB webcams on synchronization, integration complexity, cost, image quality, reliability and modularity (Table~\ref{tab:cameras}).
The D435 was selected as the primary centre sensor because it provides registered RGB-depth output needed for short-range tomato size and weight estimation.
The Raspberry Pi Camera Module 3 units were selected for the auxiliary views because they provide high-resolution RGB imaging at low cost with native CSI connectivity.
Camera arrangement was informed by geometric coverage analysis and preliminary occlusion testing, which were used to compare single-view and multi-view layouts before fixing the final geometry.
The final arrangement used one forward-facing depth camera at 0$^\circ$, two side RGB cameras at $\pm 30^\circ$, and one RGB camera below the centre camera.
At a nominal 0.5~m standoff, each side camera's viewing axis was offset by approximately 0.29~m from a forward ray at that camera (Figure~\ref{fig:layouts} and Appendix~\ref{eq:geometry}).

\lead{Compute configuration, power system, and synchronization}A distributed architecture using one Raspberry Pi 4 Model B and three Raspberry Pi Zero 2~W units was selected over a centralized single-board configuration through weighted comparison of cost, wiring complexity, modularity, and expected processing load.
The Pi 4 was assigned to RealSense ingestion, system coordination, and backend communication because these tasks imposed the greatest bandwidth and compute demand.
Each Pi Zero 2~W was assigned one auxiliary camera, eliminating the need for a multi-camera adapter and improving modularity.
Synchronization strategy was selected through comparison of hardware-triggered, sequential, and software-timestamped capture approaches (Table~\ref{tab:sync}), followed by bench testing of timing performance and implementation complexity.
The final system used software-triggered acquisition with a shared future timestamp set 1.5~s after dispatch.
This allowed the auxiliary cameras to settle before capture without additional trigger wiring.
The power system was sized using component-level power draw and an 8-hour operating requirement.
Under representative operation, the component budget totals 13.4--15.4~W, so a 20~W design ceiling was adopted as summarized in Appendix~\ref{eq:power}.
For an 8-hour deployment, this corresponded to 160~Wh required energy; with 80\% usable depth-of-discharge, a 200~Wh battery was selected.
The listed components cost CAD~485, within the CAD~500 target.

\subsection{Mechanical Design}

Mechanical design was guided by five requirements: adjustable sensing height across the fruiting zone, stable relative camera geometry during motion and capture, resistance to humidity and splash exposure, modular construction for maintenance and iteration, and compatibility with narrow greenhouse rows (Table~\ref{tab:mechanical}).

\lead{Mast design and adjustment}A telescoping single-mast architecture was selected over fixed-height and wide multi-arm concepts using a weighted decision matrix informed by grower feedback and field measurements.
Evaluation criteria included adjustability across crop growth stages, row compatibility, stability, ease of use, and fabrication complexity.
Fixed-height designs were incompatible with changes in fruiting height over the growth cycle, while wide multi-arm concepts increased cart width and interfered with row clearance.
The selected mast provided 0.8--2.2~m vertical adjustment and used a spring-loaded locking mechanism to support tool-free single-operator repositioning.
A single-mast architecture also minimized cantilevered mass and simplified alignment of all camera modules to a common rigid frame.

\lead{Environmental protection}Environmental protection requirements were defined from field observations of humidity, condensation risk, and intermittent splash exposure, then translated into minimum enclosure specifications through the engineering requirements process.
IP54 was defined as the minimum acceptable protection level, and enclosure selection was finalized by comparing available options against sealing performance, durability, and integration constraints.
The final design used an IP54-rated enclosure with sealed cable glands to meet this requirement.
Aluminium, PETG, and stainless steel were used for structural components and mounts to reduce corrosion risk and maintain dimensional stability in humid conditions.

\begin{figure*}[!t]
  \centering
  \includegraphics[width=1\linewidth]{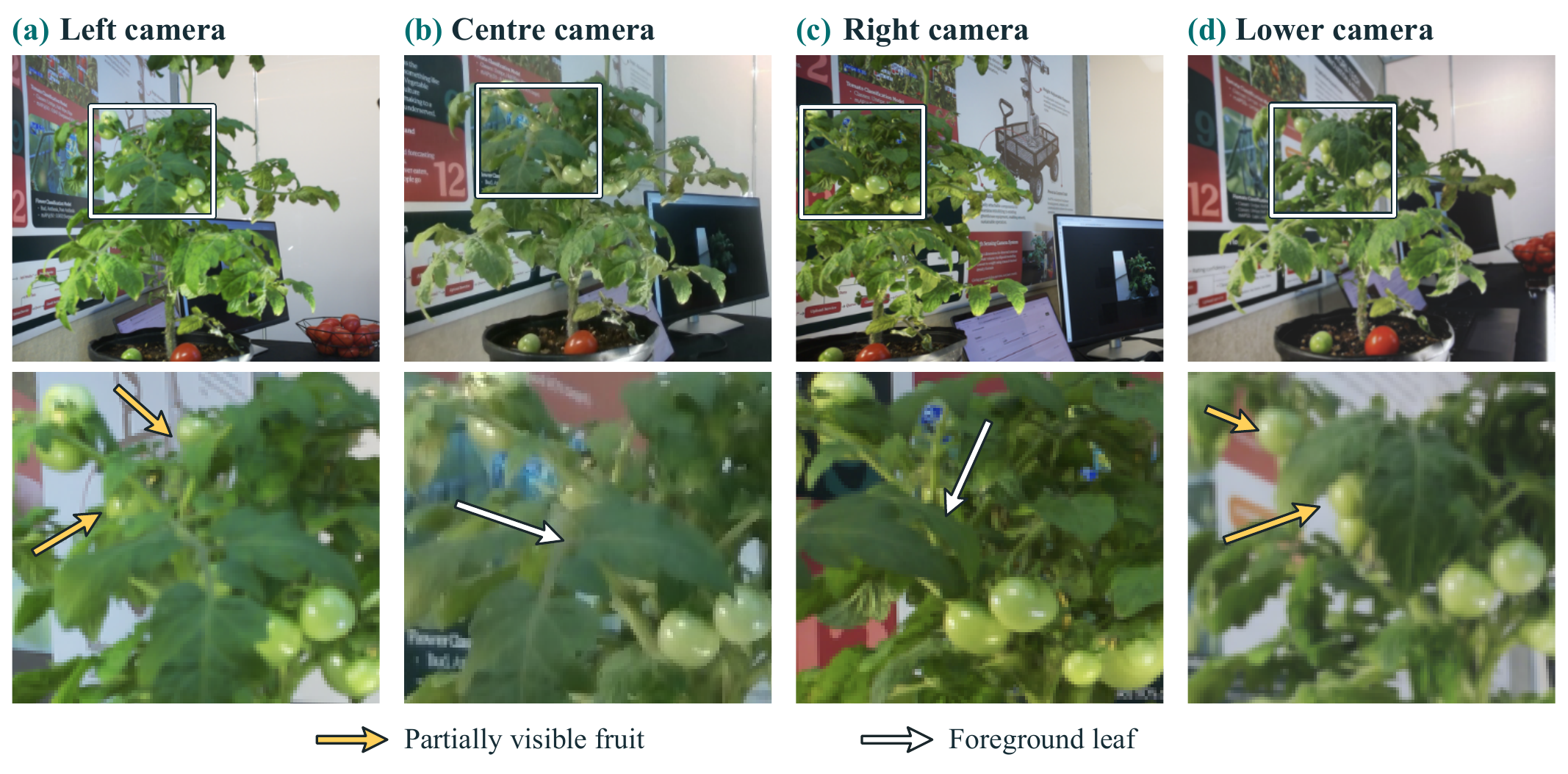}
  \caption{Four views of the same tomato plant during an indoor demonstration. The lower panels enlarge the boxed regions. Yellow arrows mark partially visible fruit and white arrows mark leaves that obscure the cluster.}
  \label{fig:views}
\end{figure*}

\lead{Camera geometry, modularity, and calibration}Camera mounting and modularity were developed through iterative prototyping, with bracket concepts evaluated for adjustability, rigidity, serviceability, and preservation of calibration.
The final camera layout used independent modular brackets attached to a common mast extrusion.
This allowed rapid adjustment and replacement of individual camera modules without changing the rest of the system.
The side-camera geometry was informed by coverage calculations and preliminary occlusion testing, which showed that angled auxiliary views improved visibility into partially occluded fruit while preserving overlap with the centre view for registration (Figure~\ref{fig:views}).
External calibration between the D435 RGB stream and each auxiliary RGB camera used shared checkerboard poses.
We estimated camera intrinsics from at least ten valid views per camera and relative poses from at least five shared views per camera pair.
Calibration relates the camera coordinate systems.
Matching individual tomatoes across views is a separate step.

\subsection{Machine Learning Design}

Machine learning design was guided by five requirements: mean average precision above 90\% at an intersection-over-union threshold of 0.50 (mAP@50) for both ripeness and flower stage detection, real-time inference suitable for a cloud-hosted microservice pipeline, robustness to the visual variability of greenhouse environments (occlusion, lighting, overlapping fruit), compatibility with low-resolution edge-captured imagery from the Raspberry Pi camera array, and minimal dependency on large labelled datasets specific to Ontario greenhouse conditions (Table~\ref{tab:learning}).

\begin{figure}[!htbp]
  \centering
  \input{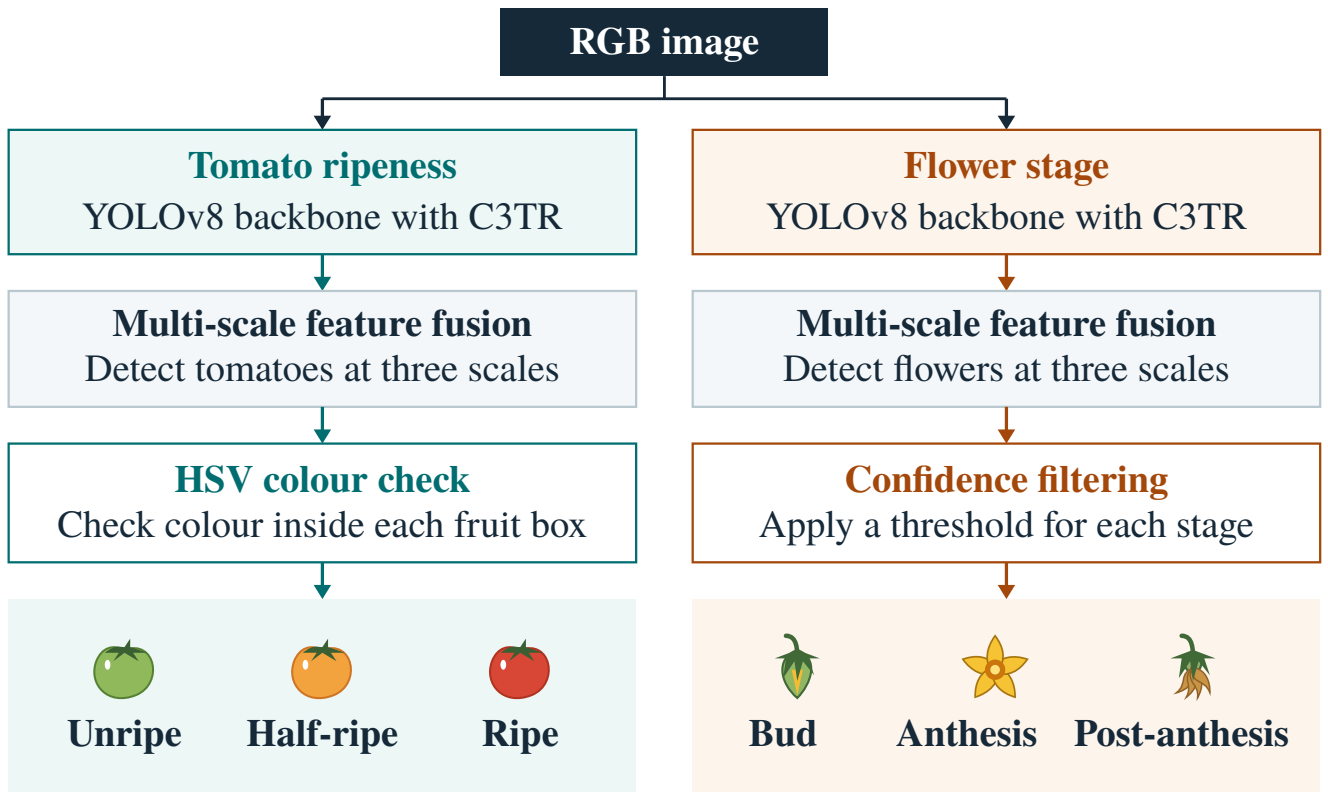}
  \caption{Tomato ripeness and flower stage detection~\cite{ripeness,pollination}. For each detected tomato, the system checks hue, saturation and value (HSV) within the bounding box. For flowers, it filters predictions using a confidence threshold specific to each stage.}
  \label{fig:detectors}
\end{figure}

\lead{Model architecture selection}The base detection framework was selected through a weighted decision matrix comparing YOLOv8 Nano, YOLOv5 Small, and Faster R-CNN across inference speed, detection accuracy, model size, ease of deployment, and community support.
We selected YOLOv8 Nano as the starting point for its balance of inference speed and detection accuracy~\cite{yolov8}.
We developed separate YOLOv8-based detectors for tomato ripeness and flower stage (Figure~\ref{fig:detectors}).
The first convolutional layer produces 64 output channels in the ripeness model~\cite{ripeness} and 16 in the flower model~\cite{pollination}.
In each backbone, we replaced a C2f block with a C3TR transformer block~\cite{c3tr}.
Its self-attention mechanism uses spatial context to help distinguish visually similar objects, such as yellow leaves and flowers.

\lead{Deployment architecture}Both models were hosted on Hugging Face Spaces using a Gradio and FastAPI server with ZeroGPU (H200) acceleration.
The inference server exposes dedicated REST API endpoints for each classification task.
A thread-safe model pool with configurable concurrency supports parallel inference requests from the microservice backend.
The hosted flower model took approximately 9~ms for inference, 1~ms for preprocessing and 20~ms for postprocessing per image.
These timings exclude network transfer and queueing.

\begin{figure}[!htbp]
  \centering
  \includegraphics[trim=33bp 11bp 19bp 35bp,clip,width=.92\linewidth]{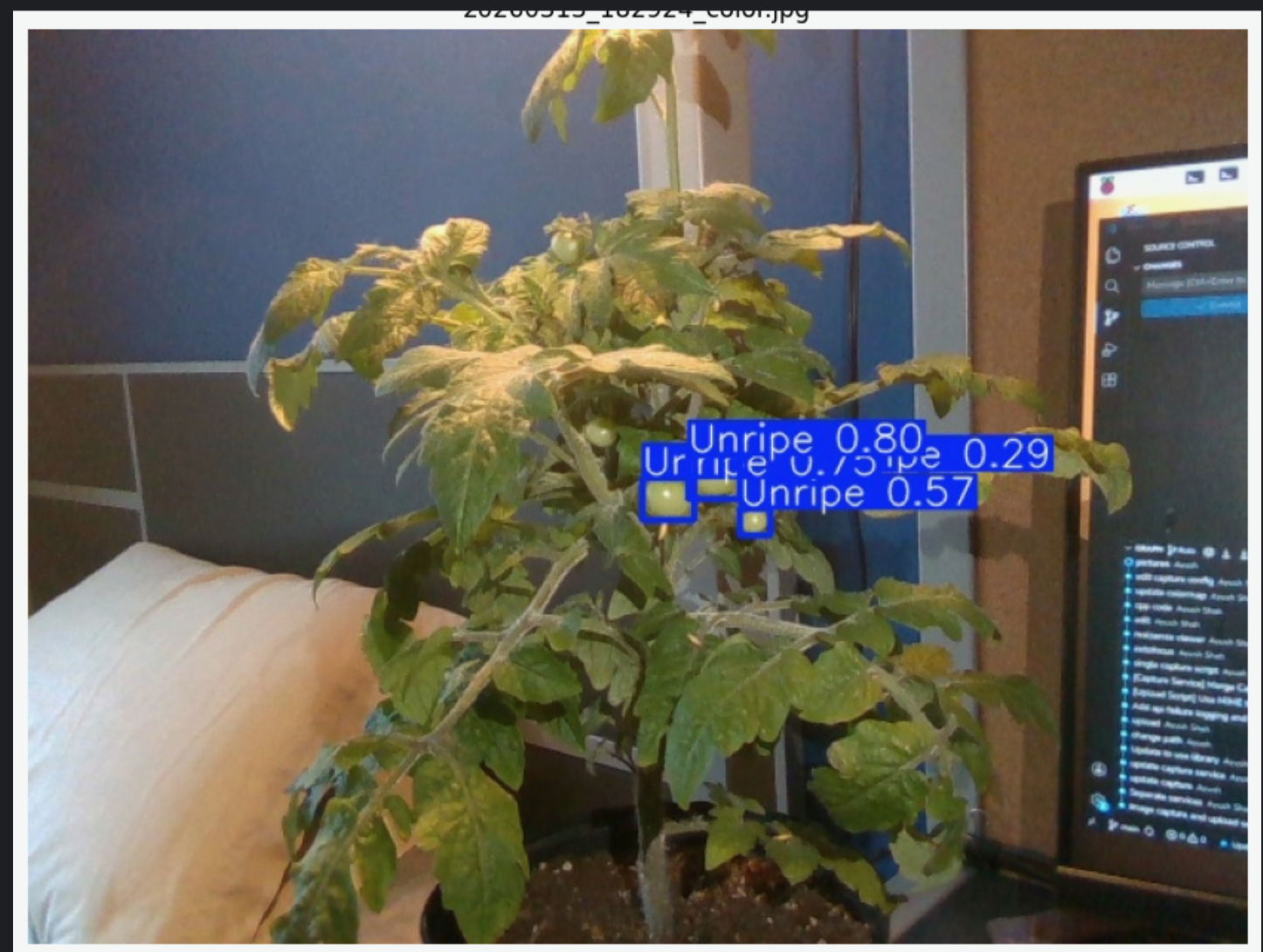}
  \caption{Ripeness predictions on an indoor scan. The boxes identify tomatoes classified as unripe.}
  \label{fig:ripeness}
\end{figure}

\lead{Tomato Ripeness Model}The Tomato Ripeness Model classifies detected fruit into three stages (Figure~\ref{fig:ripeness}): Unripe, Half-Ripe, and Ripe.
Training data was compiled from three sources: a Greenhouse Tomato dataset (372 whole-plant images, consistent with the collection in~\cite{greenhouse-tomato}), the LaboroTomato dataset~\cite{laboro} (804 on-vine images with six original classes remapped to three), and 30 manually annotated field images each sampled five times during fine-tuning.
This multi-source strategy was intended to reduce domain shift between publicly available close-up crop datasets and the whole-plant, partially occluded views captured by VineVision's camera array.
A conservative fine-tuning learning rate of 0.00005 was used to preserve base model knowledge while adapting to greenhouse-specific conditions.
The model was further augmented with an HSV colour-based post-processing classifier applied per detected region: pixels are filtered by saturation ($S > 60$) and value ($V > 60$) to isolate tomato skin, then classified by hue ranges (Red/Ripe: 0--10 and \mbox{170--180}; Orange/Half-Ripe: 10--25; Green/Unripe: 35--85).
The colour check uses thresholds of 35\% red pixels for Ripe and 25\% orange pixels for Half-Ripe.
The fine-tuned model achieved a validation mAP@50 of 0.9193~\cite{ripeness}.

\begin{figure}[!htbp]
  \centering
  \includegraphics[width=1\linewidth]{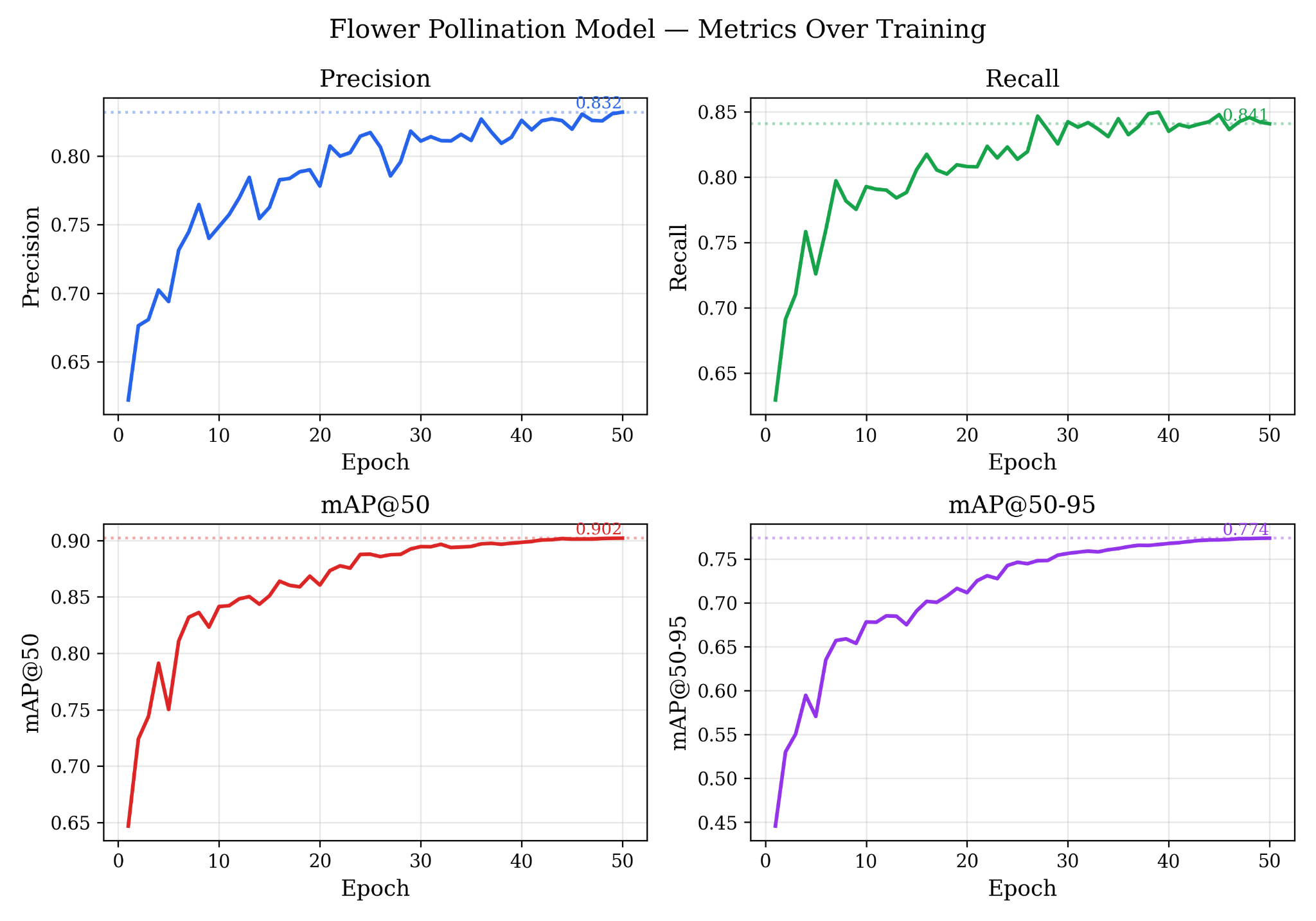}
  \caption{Flower detection metrics on the supplied validation split over 50 training epochs.}
  \label{fig:training}
\end{figure}

\begin{figure*}[!t]
  \centering
  \input{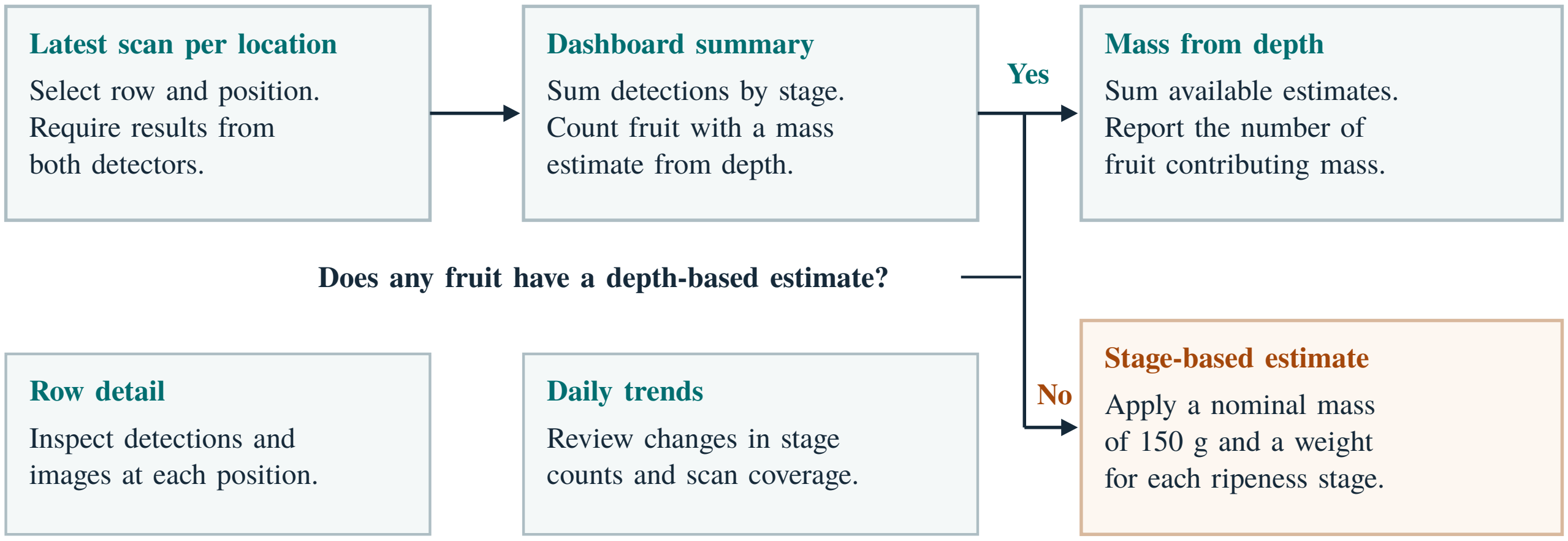}
  \caption{Dashboard workflow. The summary uses available depth-based estimates. If none are available, it uses stage counts and a nominal fruit mass.}
  \label{fig:workflow}
\end{figure*}

\lead{Flower Pollination Model}The Flower Pollination Model detects and classifies flowers into three flower stages: Bud (pre-bloom), Anthesis (actively blooming), and Post-Anthesis (post-bloom).
The model was trained on the Tomato-Flower-3-Class dataset from Kaggle~\cite{kaggle,karim} using a YOLOv8 backbone with a C3TR block.
The training set contained 14,545 images and 62,507 annotations.
We used the supplied validation split (3,636 images and 15,757 annotations) to test robustness to changes in lighting and camera orientation.
Training was conducted on a university HPC cluster with CUDA acceleration for 50 epochs (Figure~\ref{fig:training}) using a batch size of 32, image size of $640 \times 640$, AdamW optimizer, and momentum of 0.95.
Data augmentation included HSV jitter, horizontal flip, and mosaic augmentation.
Per-class confidence thresholds were tuned during inference (Bud: 0.05, Anthesis: 0.25, Post-Anthesis: 0.25) to balance precision and recall across classes with varying visual distinctiveness.
The saved training run~\cite{pollination} reports mAP@50 of 0.9020, precision of 0.832 and recall of 0.841 on this split.
Flower stage alone does not confirm successful pollination.

\subsection{Software Platform Design}

Growers identified three operational requirements for the dashboard (Table~\ref{tab:software}).
They needed access from any device without installation or IT support, results that a non-technical user could interpret without training, and reliable performance as demand varied between scanning, classification and viewing.

\lead{Monolith vs. Microservices}The primary backend architectural decision was between a monolith and independent microservices.
A monolithic deployment would have simplified initial development but introduced resource contention under the system's asymmetric load profile.
During a scan, the Raspberry Pi generates high upload volume with minimal dashboard traffic, while during harvest planning the inverse is true.
These differences motivated independent scaling of each component.
This led to a microservice architecture where the Upload Service, Classify Service, and Results Service are decoupled, each able to scale in response to its specific demand, and containerized via Docker behind a central API gateway.

\lead{Database Selection}The key database decision was whether to use a relational store such as PostgreSQL or a document store.
Each scan session produces variable-length detection records  such as fruit counts, ripeness labels, and depth measurements that differ in structure across rows and sessions.
A fixed relational schema would require significant restructuring to accommodate this variability.
MongoDB was selected for its ability to handle both raw image data and structured classification metadata within a single flexible document schema, reducing integration overhead and simplifying per-session storage.

\lead{API Design}The key API design decision was whether to expose a single unified endpoint to both clients or to separate endpoints by client type.
A unified approach would have simplified routing but coupled the Pi's upload traffic with the frontend's read requests at the API level, reintroducing the contention the microservice architecture was designed to avoid.
The gateway therefore exposes two distinct API surfaces: upload endpoints (\apiPath{/uploadData}, \apiPath{/uploadClassify}, \apiPath{/demoClassify}) for the Raspberry Pi, and results endpoints (\apiPath{/getSummaryResults}, \apiPath{/getDetailedRowData}, \apiPath{/getTrends}) for the React frontend.
The Results Service selects the most recent scan at each row and position with results from both models (Figure~\ref{fig:workflow}).
A repeat scan can replace an earlier one at the same stop, but fruit seen from adjacent stops can still be counted twice.

\section{System Implementation}\label{sec:implementation}

\begin{figure}[!htbp]
  \centering
  \includegraphics[height=.451\linewidth]{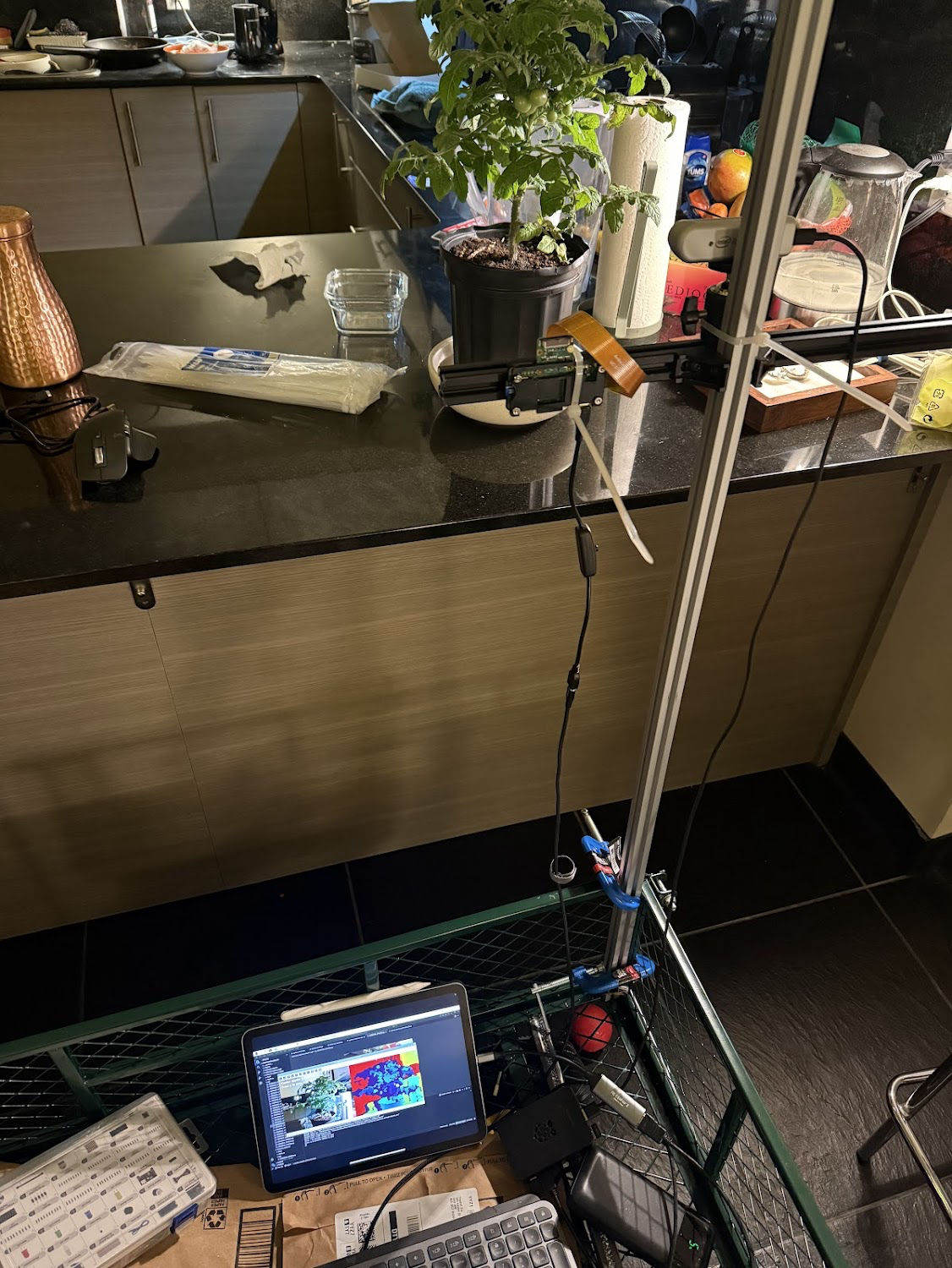}\hspace{.012\linewidth}%
  \includegraphics[height=.451\linewidth]{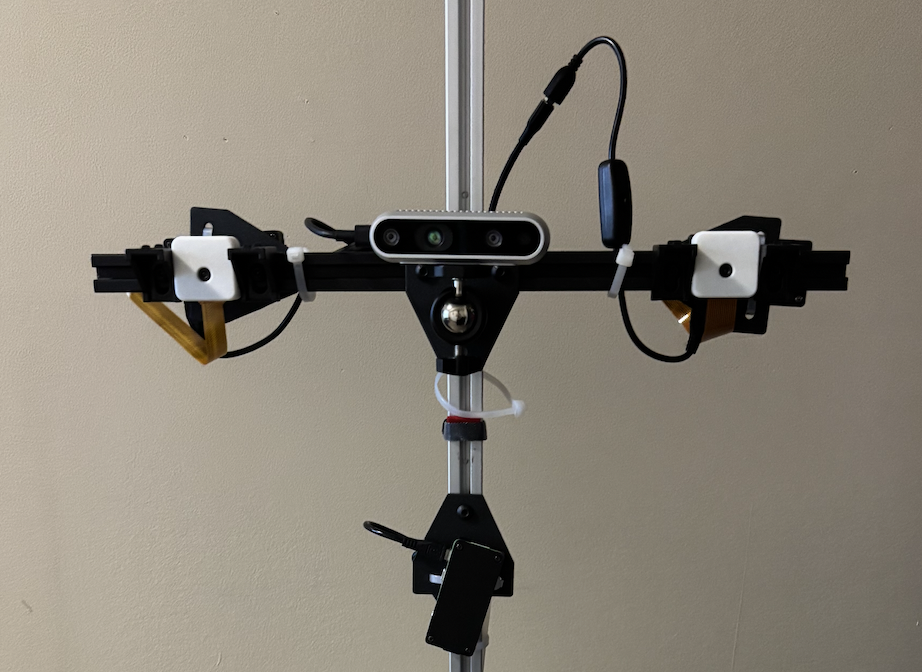}
  \caption{VineVision prototype. The cart and adjustable mast during bench testing (left) and the assembled four-camera sensing head (right).}
  \label{fig:prototype}
\end{figure}

\begin{figure*}[!t]
  \centering
  \input{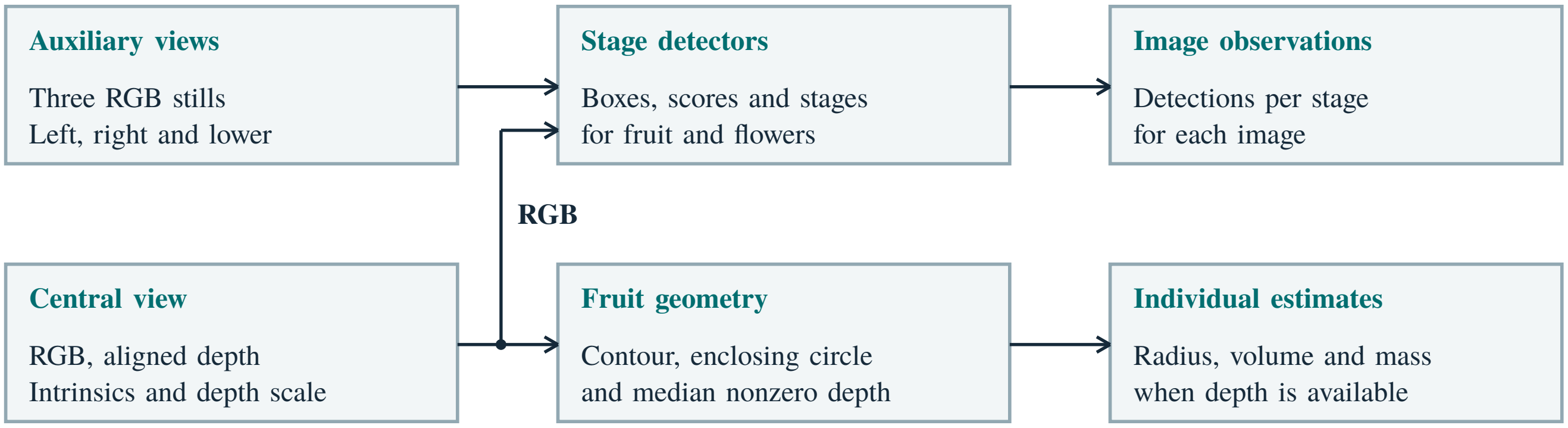}
  \caption{Processing paths for a scan. All four cameras provide colour images for detection. Only the centre camera supplies the aligned depth measurements used to estimate individual fruit mass.}
  \label{fig:pipeline}
\end{figure*}

VineVision consists of four integrated subsystems: a custom mechanical assembly, an off-the-shelf camera array, a machine learning pipeline and a software platform (Figures~\ref{fig:prototype} and~\ref{fig:pipeline}).

\subsection{Mobile Sensing Platform}

The mechanical assembly is a custom-fabricated adjustable vertical mast mounted on a modified off-the-shelf utility cart.
Mast height is repositionable throughout the growth cycle to maintain optimal camera alignment with the fruit zone.
An IP54-rated enclosure houses the compute, power, and communication hardware and is integrated into the cart frame to withstand the greenhouse environment.

The camera system consists of three off-the-shelf Raspberry Pi Camera Module 3 units for RGB image capture and one off-the-shelf Intel RealSense D435 for depth sensing.
We fabricated custom 3D-printed enclosures to mount all four cameras at fixed angles on the mast.
For tomatoes in the centre view, the system combines the fruit outline with registered depth to estimate radius, approximates each tomato as a sphere and converts volume to weight using an assumed density of 0.95~g/cm\textsuperscript{3} (Appendix~\ref{eq:weight}).
The other three cameras provide additional colour views.

\subsection{Image Processing and Row Summaries}

At each stop, the four colour images provide views of the fruit and flowers from different positions.
The centre camera also supplies a depth map aligned with its colour image.
Figure~\ref{fig:pipeline} shows how these measurements enter the two processing paths.

Two models were trained and hosted on Hugging Face Hub, a Tomato Ripeness Model (Unripe, Half-Ripe, Ripe) and a Flower Pollination Model (Bud, Anthesis, Post-Anthesis).
Scan data is transmitted to a cloud-hosted microservice backend, processed, and delivered through a custom React dashboard.
The dashboard presents summary results, detailed row data and trends over time.
When depth-based estimates are available, it sums only those estimates.
Otherwise, it uses a nominal 150~g per fruit weighted by ripeness stage.
The 30-fruit trial evaluated individual weight estimates independently of this fallback.

\begin{figure}[!htbp]
  \centering
  \includegraphics[width=.493\linewidth]{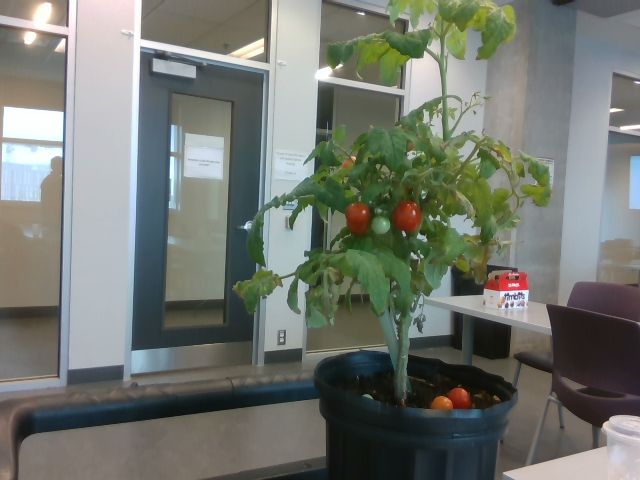}\hfill%
  \includegraphics[width=.493\linewidth]{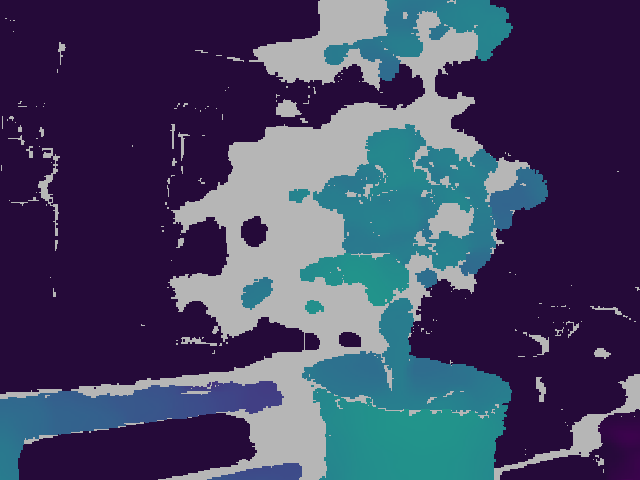}\\[3pt]
  \includegraphics[width=.84\linewidth]{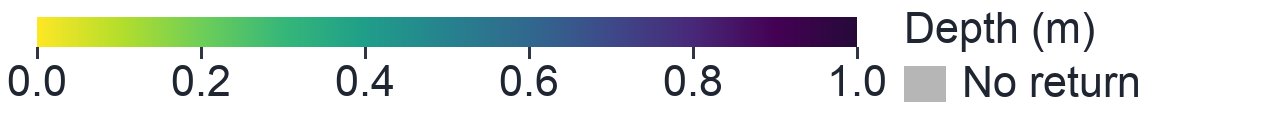}
  \caption{Colour image and registered depth map from the centre camera, frame F08. Grey marks pixels with no reading (61,288 of 307,200 pixels). The colour scale saturates at 1~m for display.}
  \label{fig:depth}
\end{figure}

\begin{figure*}[!t]
  \centering
  \includegraphics[width=\textwidth]{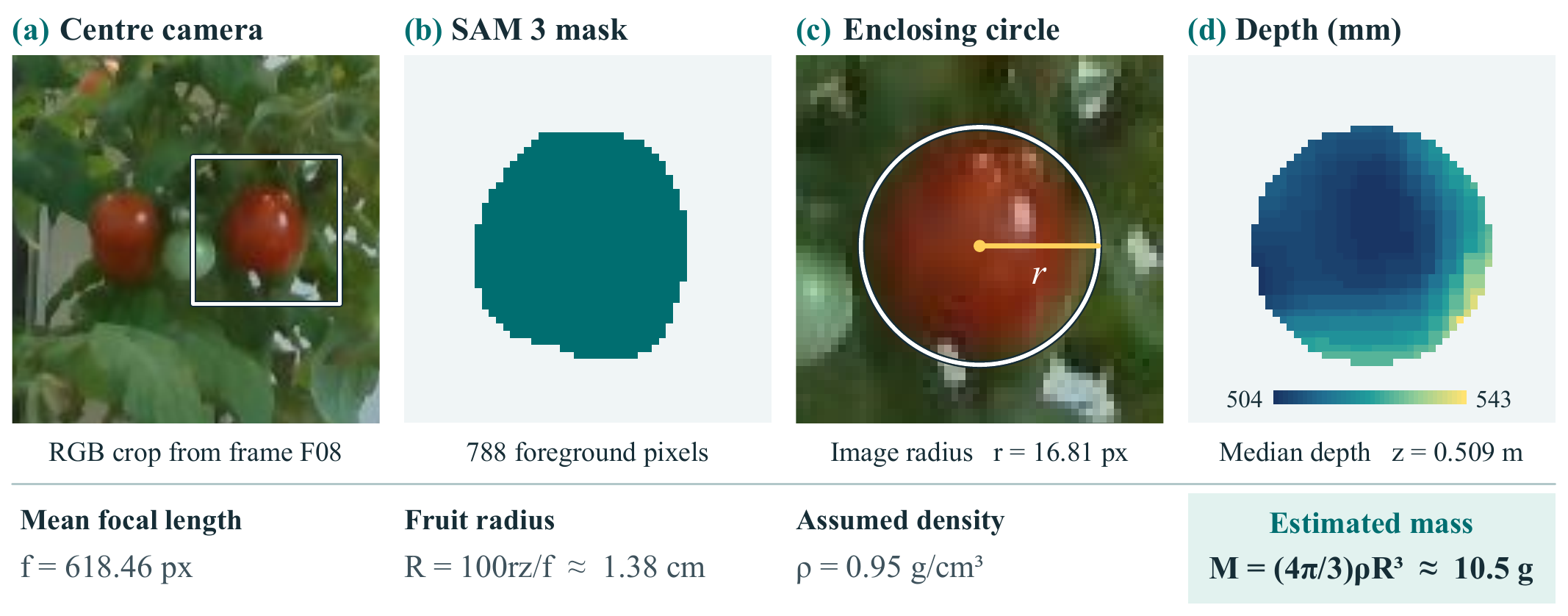}
  \caption{Individual fruit mass estimation from frame F08 (Figure~\ref{fig:depth}). We ran SAM~3~\cite{sam3} on the original image to segment the boxed tomato. The enclosing circle and median depth give an estimated mass of 10.5~g. This example is separate from the 30-fruit validation trial.}
  \label{fig:mass-example}
\end{figure*}

A tomato can be visible in the colour image (Figure~\ref{fig:depth}) even when the sensor returns no distance for part of its surface.
The mass calculation uses the nonzero depth readings inside the circle enclosing the fruit (Figure~\ref{fig:mass-example}).

\section{Experimental Evaluation and Results}\label{sec:evaluation}

We first tested the hardware, detectors and software independently, then evaluated the integrated prototype against the operational requirements in Section~\ref{sec:methods}.
The experiments measured fruit recall, capture timing, detector performance and individual fruit mass.
We also examined mechanical stability, power requirements, hardware cost and dashboard usability.

\subsection{Camera Coverage and System Performance}

The preliminary occlusion study used two tomato plants.
We tested each camera layout on five scenes and measured recall as the fraction of manually labelled tomatoes detected.
The centre depth camera alone achieved 71\% recall, four cameras stacked vertically achieved 79\%, and the angled four-camera arrangement achieved 85\% (Figure~\ref{fig:layouts} and Table~\ref{tab:coverage}).
Only the centre depth camera provided the measurements required for individual fruit weight estimation.

With four cameras in both layouts, recall was six percentage points higher for the angled array than for the vertical stack.
Oblique views may reveal fruit hidden by leaves.

Preliminary synchronization tests showed that a USB webcam configuration introduced 50--150~ms of inter-camera jitter, producing visible misalignment between views.
Early motion and loading tests also showed that friction-based mounts and the initial mast configuration did not provide sufficient rigidity for reproducible captures.
The final stereo calibration yielded root mean square reprojection errors of 0.41 px and 0.47 px.

Across 20 stop-and-capture trials on the assembled system, logged local capture latency ranged from 0.77~s to 1.05~s, upload latency ranged from 2.1~s to 3.1~s, and the recorded interval to server receipt ranged from 2.9~s to 4.3~s.
Inter-camera skew was below 80~ms against the 100~ms target.

Mechanical stability during normal operation was assessed qualitatively through pushing, turning, stopping, mast adjustment, and manual tilt checks.
As seen in Table~\ref{tab:stability}, the system remained stable under normal workload, with no visible sway, no wheel lift, no forward pitch during stopping, and no observable mast slip under payload.
The listed components cost CAD~485 (Table~\ref{tab:bom}).
The power budget of 13.4--15.4~W falls below the 20~W design ceiling (Appendix~\ref{eq:power}).
We sized the battery for an eight-hour shift.

Further hardware and mechanical validation should focus on long-duration robustness and real deployment conditions.
It should include full-shift battery endurance under repeated capture and upload cycles, long-term calibration drift after extended cart motion and repeated mast adjustments, mechanical stability and vibration sensitivity during movement over uneven greenhouse surfaces, and thermal performance of the Raspberry Pi nodes during sustained operation.
Additional fault testing under temporary camera, power, or network interruptions would clarify system reliability and recovery behaviour.
These tests would strengthen confidence that the prototype not only meets its nominal specifications, but can also maintain performance, stability, and usability during continuous greenhouse deployment.

\subsection{Ripeness and Flower Stage Detection}

Early pollination model training on a local development machine (Apple MPS backend) revealed that the standard YOLOv8 Nano backbone struggled to distinguish between Anthesis and Post-Anthesis classes due to subtle visual differences, motivating the introduction of the C3TR Transformer block for improved contextual reasoning.
Initial ripeness classification using the neural network alone showed inconsistent performance under variable greenhouse lighting, with the model frequently misclassifying Half-Ripe tomatoes as either Unripe or Ripe depending on illumination.
This finding led to the development of the hybrid HSV colour post-processing classifier as a complementary verification step.
Fine-tuning used whole-plant images to match the camera array's perspective.

\begin{samepage}
The saved validation results~\cite{ripeness,pollination} show mAP@50 of 91.93\% for ripeness and 90.20\% for flower stage, both above the 90\% target.
Precision and recall were 90.42\% and 84.26\% for ripeness and 83.19\% and 84.08\% for flower stage, respectively.
Per-class analysis of the flower model gave AP@50 values of 0.910 for Bud, 0.949 for Anthesis and 0.846 for Post-Anthesis.
\par\end{samepage}

At the operating point in Figure~\ref{fig:confusion}, Post-Anthesis precision was 68.3\%.
Most false positives had no matching annotation.
Post-Anthesis accounted for only 8.6\% of training annotations~\cite{kaggle}.
Fewer examples and subtle visual differences from Anthesis may explain the lower AP@50.

\begin{figure}[!htbp]
  \centering
  \input{figures/confusion.tex}
  \caption{Flower stage confusion matrix for the supplied validation split. Rows give predictions and columns give reference labels. The last row counts missed flowers and the last column counts unmatched predictions.}
  \label{fig:confusion}
\end{figure}

We deliberately used paired views of the same flower scenes to test robustness to changes in lighting and camera orientation.
Of the 3,636 validation images, 3,635 had a training counterpart.

The team also reported 90.20\% mAP@50 for the flower detector on a separate set of photographs excluded from training.

Further machine learning validation should focus on longitudinal performance across a full growing season, as model accuracy may degrade as plant canopy density increases and fruit appearance shifts over time.
Testing on tomato varieties beyond the training distribution would quantify generalization limits.
Future tests should hold out entire plants and growing sessions before augmentation.
A fruit set model could then link the flower observations to the formation of new tomatoes.

\subsection{Software Performance}

An initial prototype demonstration confirmed that the camera, backend and dashboard worked together.
Non-technical users had difficulty navigating the dashboard, and the application took approximately 45 seconds to return results for one image.

After the transition to a microservice backend and the dashboard redesign, eight testers identified 12 usability defects.
We resolved these defects and the integrated system passed all 25 test cases.
The redesigned application returned results in approximately 4 seconds per image in a later demonstration.
Network and queue conditions differed between demonstrations.

\subsection{Individual Fruit Mass Estimation}

\begin{figure}[!htbp]
  \centering
  \includegraphics[width=1\linewidth]{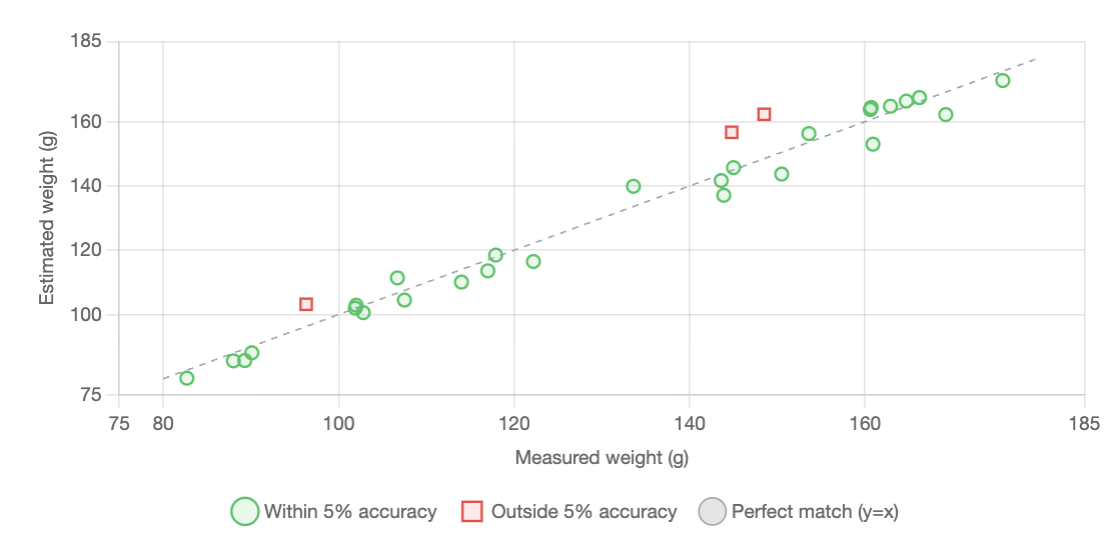}
  
  \caption{Estimated and measured weight of 30 tomatoes. Red markers indicate estimates outside the 5\% tolerance.}
  \label{fig:mass}
\end{figure}

We compared individual mass estimates with manually measured weights for 30 tomatoes.
Twenty-seven estimates (90\%) fell within 5\% of the measured weight (Figure~\ref{fig:mass}).
All three estimates outside this tolerance exceeded the measured weight.
The sample is too small to establish whether the method systematically overestimates mass.

\section{Discussion and Limitations}\label{sec:discussion}

The camera comparison and the mass trial address different parts of the harvest estimate.
The angled array recorded the highest recall in the preliminary comparison, but an extra detection only contributes a depth-based mass estimate if the fruit is also visible in the centre view and has usable depth.
This distinction matters most when a leaf obscures the centre view and a side camera provides the only clear image of a fruit.

For example, suppose a row summary contains three detected tomatoes, two with depth-based mass estimates and one visible only from the side.
The dashboard sums the two available estimates.
It applies the nominal 150~g fallback only when no depth-based estimates are available.
Reporting the number of fruit with usable depth alongside each mass total would let growers judge how much of the detected crop the estimate covers.

Repeated observations introduce a different source of error.
A fruit seen from adjacent stops may be counted twice, inflating the row count.
Testing both effects requires identifying the same fruit across camera views and stops, as in the registration problem studied by Fonteijn et al.~\cite{fonteijn}.
A useful follow-up would compare unique fruit counts and the fraction of those fruit with valid mass estimates for each camera layout.

The paired flower images let us examine how the detector handled changes in brightness and orientation while holding the scene constant.
The separate photographs tested detection on new images.
Evaluating additional greenhouses would show how well the model transfers across sites.
Comparing ripeness predictions with and without the HSV colour check on the same unseen plants would isolate its effect under changing illumination.

Three practical limitations also affect field use.
First, the system lacks autonomous positional awareness within the greenhouse, requiring an operator to manually navigate the cart along each row.
This dependency on human intervention limits scan frequency and introduces variability in data collection consistency, as coverage is contingent on grower availability rather than a fixed autonomous schedule.
Second, the mast and camera positioning were designed specifically around the growth geometry of tomato vines, meaning the system cannot be directly redeployed for other greenhouse crops such as peppers or cucumbers without mechanical redesign of the mast height range and camera angles.
Third, the weight estimation pipeline approximates each tomato as a sphere when converting depth measurements to volume.
Occluded, clustered, or irregularly shaped fruit may produce less accurate volume estimates, introducing compounding uncertainty into the estimate of kilograms per row.

VineVision currently operates as a standalone system with no integration into existing greenhouse management platforms such as Priva.
Without this integration, growers must manually cross-reference VineVision's row summaries with their existing operational workflows, reducing the practical utility of the system in a commercial setting.
Supporting other crops would require both new training data and changes to the mechanical design.

\section{Deployment, Sustainability and Safety Considerations}\label{sec:deployment}

\subsection{Deployment and Sustainability}

VineVision's sustainability was evaluated across three pillars using Adjusted GPM for social impact, SDG analysis for economic impact, and GRANTA EcoAudit with TCP Circular Economy analysis for environmental impact.

\lead{Social}VineVision was designed to reduce the need for manual crop counting.
The cart still requires an operator to navigate each row.
The main risk is transition management, as workers without structured onboarding may be disadvantaged by the shift to a technology-dependent workflow.

\lead{Economic}The listed hardware cost was CAD~485 and the cart requires no permanent greenhouse modifications.
The bill of materials covers cart modifications and battery mounting hardware.
It excludes the cart and battery themselves.
Ongoing cloud computing fees and operator time add to the total cost of ownership.
Commercial savings depend on how much the system improves harvest planning.

\lead{Environmental}Over a three-year lifespan, the GRANTA Eco Audit estimated gross emissions of 84.4~kg CO$_2$e, including 62.6 kg CO$_2$e for material production and 20.1 kg CO$_2$e for use.
The model assumed 208 operating days per year and a 20~W power budget.
The estimated recycling credit was 6.3~kg CO$_2$e.
Consolidating the processors could reduce the electronics inventory, although any change would need to preserve the timing performance of the camera array.

\subsection{Operational Safety and Privacy}

Electrical safety was addressed by housing the Power and Control Unit in an IP54-rated enclosure, selected in accordance with IEC 60529 to protect against moisture and dust ingress inherent to the greenhouse environment~\cite{iec60529}.
The rating applies to the enclosure.
Electrical safety of the assembled cart, including the exposed connections, requires separate verification before industrial deployment.

Mechanical safety was considered in the context of manual operation by a single operator in shared workspace conditions where greenhouse workers are present.
The mast assembly includes a locking mechanism to prevent unintended height displacement during operation, reducing the risk of the mast dropping unexpectedly onto a worker.
Cart stability under full mast and camera load was addressed during the mechanical design phase to minimize tip-over risk.

Data privacy was considered because VineVision operates in an active workplace.
Worker face blurring was included in the image processing pipeline.
A queued image may be stored before processing, so the original upload, annotated image, dashboard and retained copies all require privacy and access checks.

Risk assessment was conducted using a Risk Matrix framework, evaluating each identified hazard against likelihood and severity to prioritize mitigation efforts.
The highest priority risks identified were electrical fault in a humid environment, mechanical instability of the cart under mast load, and unauthorized data access.
The design controls described above address these risks.
The evaluation did not include formal certification or a privacy audit.

\section{Conclusion and Future Work}\label{sec:conclusion}

VineVision demonstrated the use of mobile, infrastructure-light computer vision for greenhouse tomato monitoring.
In preliminary testing, the angled four-camera array detected 85\% of labelled tomatoes, compared with 79\% for the vertical array and 71\% for the centre camera alone.
Both detectors exceeded 90\% mAP@50 on their validation sets.
We also tested the flower detector on separate photographs excluded from training.
Weight estimation fell within 5\% of ground truth for 27 of the 30 tested tomatoes.
The microservice backend supported the system's asymmetric load profile, and the cart-mounted design required no permanent greenhouse modifications.
The main unresolved questions are how to locate the cart reliably within a row and how closely scan-based estimates agree with commercial harvest weights over a full season.

The prototype evaluation suggests four priorities for future research and field deployment.
First, autonomous row navigation should be implemented with repeatable row and position identifiers to eliminate operator dependency during scanning and improve data collection consistency.
Second, the ML models and mechanical mast design should be extended to support additional crop types, specifically peppers and cucumbers, to assess how well the approach transfers across greenhouse crops.
Third, VineVision should be integrated with existing greenhouse management platforms such as Priva to embed yield forecasts directly into growers' existing operational workflows, removing the need to cross-reference systems manually.
Fourth, a full-season deployment in a live commercial greenhouse should be conducted to compare predicted and harvested kilograms for each row at a fixed lead time, using the grower's own estimate as a baseline.

\section*{Acknowledgments}

We would like to thank our supervisor, Professor Roydon Fraser, whose invaluable insights helped shape this project.
We are also grateful to Professor Reem Roufail for her steadfast guidance.
Finally, we appreciate the opportunity to learn from industry experts.
We thank Ron Dutton (Guelph Greenhouse Technician), Ivan Fluit (Priva Representative), Daniel Terlizzese (Research at OGVG), Chad Brian (Grower at DC Farms), and Matthew Rose (CTO of Ceragen) for providing us with invaluable domain knowledge.

We used OpenAI's ChatGPT to assist with preliminary research, literature review, data analysis and graph generation.

\onecolumn
\bodytype
\setcounter{section}{0}
\renewcommand{\thesection}{\Alph{section}}
\renewcommand{\theHsection}{app.\Alph{section}}
\titleformat{\section}{\sectiontype}{Appendix~\thesection.}{.5em}{}
\setlength{\parindent}{0pt}
\counterwithin{table}{section}
\counterwithin{equation}{section}
\renewcommand{\thetable}{\Alph{section}.\arabic{table}}
\renewcommand{\theequation}{\Alph{section}.\arabic{equation}}

\section{Engineering Specifications}

\setlength{\parskip}{10pt}

\begin{minipage}{\linewidth}
\tabletitle{Hardware User Requirements and Engineering Specifications}\label{tab:hardware}
\smalltype
\setlength{\tabcolsep}{7pt}
\renewcommand{\arraystretch}{1.14}
\begin{tabularx}{\linewidth}{@{}LLL@{}}
\toprule
\tabhead{User Requirement} & \tabhead{Engineering Specification} & \tabhead{Final Design Response} \\
\midrule
Multi-view sensing for fruit detection and sizing & $\geq$1 depth sensor + auxiliary RGB views & 1 $\times$ Intel RealSense D435 + 3 $\times$ RPi Camera Module 3 \\
\addlinespace[3.0pt]
Reduce occlusion while preserving overlap & Side-view coverage with shared overlap region & Centre depth camera, two side views and a lower RGB view \\
\addlinespace[3.0pt]
Low-cost architecture & Listed hardware cost $<$ CAD~500 & Final BOM cost: CAD~485 \\
\addlinespace[3.0pt]
Mobile and low-power & Average draw $\leq$ 20~W, battery-operable & 13.4--15.4~W budget, 200~Wh battery selected \\
\addlinespace[3.0pt]
Reliable synchronized capture & Multi-node capture skew $<$ 100~ms & Software-triggered capture with $<$ 80~ms skew \\
\bottomrule
\end{tabularx}
\end{minipage}

\begin{minipage}{\linewidth}
\tabletitle{Mechanical User Requirements and Engineering Specifications}\label{tab:mechanical}
\smalltype
\setlength{\tabcolsep}{7pt}
\renewcommand{\arraystretch}{1.14}
\begin{tabularx}{\linewidth}{@{}LLL@{}}
\toprule
\tabhead{User Requirement} & \tabhead{Engineering Specification} & \tabhead{Final Design Response} \\
\midrule
Adjustable sensing height for greenhouse tomato plants & 0.8--2.2~m height range & Telescoping mast with spring-loaded lock \\
\addlinespace[3.0pt]
Stable sensor geometry & No observable drift during normal operation & Bolted tab-and-slot mounts \\
\addlinespace[3.0pt]
Greenhouse durability & Enclosure $\geq$ IP54, corrosion-resistant materials & IP54 enclosure, PETG mounts, stainless hardware \\
\addlinespace[3.0pt]
Modular iteration and maintenance & Replaceable subassemblies & Independent camera mounts on common mast \\
\bottomrule
\end{tabularx}
\end{minipage}

\begin{minipage}{\linewidth}
\tabletitle{Machine Learning User Requirements and Engineering Specifications}\label{tab:learning}
\smalltype
\setlength{\tabcolsep}{7pt}
\renewcommand{\arraystretch}{1.14}
\begin{tabularx}{\linewidth}{@{}LLL@{}}
\toprule
\tabhead{User Requirement} & \tabhead{Engineering Specification} & \tabhead{Final Design Response} \\
\midrule
Accurate ripeness classification for yield forecasting & Ripeness model mAP@50 $\geq$ 0.90 & Fine-tuned model mAP@50 of 0.9193 \\
\addlinespace[3.0pt]
Accurate flower stage detection for growth tracking & Flower model mAP@50 $\geq$ 0.90 & 14,545 training images and validation mAP@50 of 0.9020 \\
\addlinespace[3.0pt]
Real-time inference compatible with scan workflow & Inference latency $\leq$ 15~s per image & About 30~ms per flower image on the server \\
\addlinespace[3.0pt]
Detection on the validation sets & $\geq$ 80\% precision and recall & Precision and recall of 90.42\% and 84.26\% for fruit, 83.19\% and 84.08\% for flowers \\
\addlinespace[3.0pt]
Deployable without on-site GPU hardware & Cloud-hosted inference, no local GPU & HuggingFace Spaces with ZeroGPU; REST API \\
\bottomrule
\end{tabularx}
\end{minipage}

\begin{minipage}{\linewidth}
\tabletitle{Software and Dashboard Platform Engineering Specifications}\label{tab:software}
\smalltype
\setlength{\tabcolsep}{7pt}
\renewcommand{\arraystretch}{1.14}
\begin{tabularx}{\linewidth}{@{}LL@{}}
\toprule
\tabhead{User Requirement} & \tabhead{Engineering Specification} \\
\midrule
Accessible on any device without installation & Web-based React frontend, no client software required \\
\addlinespace[3.0pt]
Interpretable by non-technical users & Three dashboard views: summary results, detailed row data, trends \\
\addlinespace[3.0pt]
Handle dynamic load across system phase & Independent microservices scaled per component via Docker \\
\addlinespace[3.0pt]
Store images and classification metadata together & MongoDB document store with flexible per-session schema \\
\bottomrule
\end{tabularx}
\end{minipage}

\clearpage

\section{Weighted Decision Matrices}

\setlength{\parskip}{6pt}

\begin{minipage}{\linewidth}
\tabletitle{Camera Platform Selection Matrix}\label{tab:cameras}
\smalltype
\setlength{\tabcolsep}{7pt}
\renewcommand{\arraystretch}{1.14}
\begin{tabularx}{\linewidth}{@{}Lccccc@{}}
\toprule
\tabhead{Criterion} & \tabhead{Weight} & \tabhead{\shortstack{RPi Camera\\Module 3}} & \tabhead{\shortstack{Weighted\\Score}} & \tabhead{\shortstack{USB Webcam\\Array}} & \tabhead{\shortstack{Weighted\\Score}} \\
\midrule
Synchronization performance & 0.30 & 5 & 1.50 & 2 & 0.60 \\
Integration complexity & 0.20 & 4 & 0.80 & 3 & 0.60 \\
Cost & 0.15 & 4 & 0.60 & 3 & 0.45 \\
Image quality & 0.15 & 4 & 0.60 & 3 & 0.45 \\
Reliability & 0.10 & 4 & 0.40 & 3 & 0.30 \\
Modularity & 0.10 & 5 & 0.50 & 2 & 0.20 \\
\midrule
\textbf{Total} & \textbf{1.00} &  & \textbf{4.40} &  & \textbf{2.60} \\
\bottomrule
\end{tabularx}
\end{minipage}

\begin{minipage}{\linewidth}
\tabletitle{Synchronization Method Selection Matrix}\label{tab:sync}
\smalltype
\setlength{\tabcolsep}{3.6pt}
\renewcommand{\arraystretch}{1.14}
\begin{tabularx}{\linewidth}{@{}Lccccccc@{}}
\toprule
\tabhead{Criterion} & \tabhead{Weight} & \tabhead{Sequential} & \tabhead{Score} & \tabhead{Shared time} & \tabhead{Score} & \tabhead{Hardware} & \tabhead{Score} \\
\midrule
Timing performance & 0.30 & 2 & 0.60 & 4 & 1.20 & 5 & 1.50 \\
Wiring complexity & 0.25 & 5 & 1.25 & 4 & 1.00 & 1 & 0.25 \\
Implementation simplicity & 0.20 & 5 & 1.00 & 4 & 0.80 & 2 & 0.40 \\
Reliability & 0.15 & 2 & 0.30 & 4 & 0.60 & 5 & 0.75 \\
Scalability & 0.10 & 2 & 0.20 & 4 & 0.40 & 4 & 0.40 \\
\midrule
\textbf{Total} & \textbf{1.00} &  & \textbf{3.35} &  & \textbf{4.00} &  & \textbf{3.30} \\
\bottomrule
\end{tabularx}
\end{minipage}

\setlength{\parskip}{3pt}
\bodytype

\section{Design Calculations}

\setlength{\abovedisplayskip}{5pt}
\setlength{\belowdisplayskip}{5pt}
\setlength{\abovedisplayshortskip}{4pt}
\setlength{\belowdisplayshortskip}{4pt}

\subsection*{Side-camera viewing geometry}

At a nominal standoff distance of 0.5~m and a side-view angle of 30$^\circ$, the lateral offset of the viewing axis relative to a forward ray from the same camera is
\begin{equation}\label{eq:geometry}
  x = d\tan(\theta) = 0.5\tan(30^\circ) \approx 0.289\,\mathrm{m}
\end{equation}

The actual overlap with the centre view also depends on camera spacing, field of view and canopy depth.

\subsection*{Power budget used for sizing}

The Raspberry Pi 4, three Raspberry Pi Zero nodes, RealSense sensor and peripherals give the following component power budget.
\begin{equation}\label{eq:power}
  P = 5.1 + 2.7 + 3.5 + (2.1\text{ to }4.1) = 13.4\text{ to }15.4\,\mathrm{W}
\end{equation}

At the 20~W design ceiling, an eight-hour shift requires 160~Wh.
At 80\% usable capacity, the nominal battery capacity is $160/0.80 = 200\,\mathrm{Wh}$.

\subsection*{Individual tomato weight estimation}

The software fits a minimum enclosing circle of radius $r$ pixels to each segmented tomato.
It takes the median of the nonzero depth readings inside the circle.
If none are available, the fruit receives no depth-based estimate (Figure~\ref{fig:depth}).
Let $z$ be the median distance in metres and $f$ the mean of the horizontal and vertical focal lengths in pixels.
The estimated radius $R$ in centimetres and mass $M$ in grams are
\begin{equation}\label{eq:weight}
  R = 100\,\frac{rz}{f} \qquad\qquad M = \frac{4\pi}{3}\,\rho R^3
\end{equation}

The model assumes a density $\rho$ of 0.95~g/cm\textsuperscript{3}.
Because mass scales with the cube of radius, a 2\% overestimate of radius increases estimated mass by 6.1\%.

\clearpage

\bodytype

\section{Verification Tables}

\setlength{\parskip}{13pt}

\begin{minipage}{\linewidth}
\tabletitle{Occlusion Test Coverage}\label{tab:coverage}
\smalltype
\setlength{\tabcolsep}{7pt}
\renewcommand{\arraystretch}{1.14}
\begin{tabularx}{\linewidth}{@{}Lcc@{}}
\toprule
\tabhead{Configuration} & \tabhead{Scenes tested} & \tabhead{Recall} \\
\midrule
Centre depth camera only & 5 & 71\% \\
\addlinespace[3.0pt]
Vertical four-camera arrangement & 5 & 79\% \\
\addlinespace[3.0pt]
Angled four-camera arrangement & 5 & 85\% \\
\bottomrule
\end{tabularx}
\par\smallskip\smalltype The study used two tomato plants. Each percentage gives the aggregate recall for one layout, measured as the fraction of manually labelled tomatoes detected.
\end{minipage}

\begin{minipage}{\linewidth}
\tabletitle{Qualitative Operational Stability Assessment}\label{tab:stability}
\smalltype
\setlength{\tabcolsep}{7pt}
\renewcommand{\arraystretch}{1.14}
\begin{tabularx}{\linewidth}{@{}LL@{}}
\toprule
\tabhead{Test Condition} & \tabhead{Observation} \\
\midrule
Straight pushing on flat surface & Stable, no visible sway \\
\addlinespace[3.0pt]
Turning at normal walking speed & Stable, no wheel lift \\
\addlinespace[3.0pt]
Stopping from motion & Stable, no forward pitch \\
\addlinespace[3.0pt]
Mast adjustment under payload & No observable slip \\
\addlinespace[3.0pt]
Manual lateral tilt & Stable under normal workload \\
\bottomrule
\end{tabularx}
\end{minipage}

\begin{minipage}{\linewidth}
\tabletitle{VineVision BOM}\label{tab:bom}
\smalltype
\setlength{\tabcolsep}{7pt}
\renewcommand{\arraystretch}{1.14}
\begin{tabularx}{\linewidth}{@{}>{\raggedright\arraybackslash}p{.305\linewidth}crrL@{}}
\toprule
\tabhead{Item} & \tabhead{Quantity} & \tabhead{\shortstack{Unit Cost\\(CAD)}} & \tabhead{\shortstack{Subtotal\\(CAD)}} & \tabhead{Notes} \\
\midrule
Raspberry Pi 4 Model B & 1 & 95 & 95 & Central coordination and backend communication \\
\addlinespace[3.0pt]
Raspberry Pi Zero 2~W & 3 & 24 & 72 & One per auxiliary camera node \\
\addlinespace[3.0pt]
Intel RealSense D435 & 1 & 180 & 180 & Central RGB-depth sensing \\
\addlinespace[3.0pt]
Raspberry Pi Camera Module 3 & 3 & 25 & 75 & Auxiliary RGB cameras \\
\addlinespace[3.0pt]
2020 aluminum extrusion / mast structure & 1 lot & 18 & 18 & Mast and mounting frame \\
\addlinespace[3.0pt]
Utility cart / base modifications & 1 lot & 10 & 10 & Prototype base allocation \\
\addlinespace[3.0pt]
IP54 enclosure & 1 & 12 & 12 & Electronics protection \\
\addlinespace[3.0pt]
Cable glands, wiring, connectors & 1 lot & 8 & 8 & Sealing and interconnects \\
\addlinespace[3.0pt]
PETG for printed mounts & 1 lot & 6 & 6 & Camera brackets and holders \\
\addlinespace[3.0pt]
Stainless steel fasteners and hardware & 1 lot & 4 & 4 & Corrosion-resistant assembly \\
\addlinespace[3.0pt]
Battery mount / power integration hardware & 1 lot & 5 & 5 & Mounting and distribution hardware \\
\midrule
\textbf{Total} &  &  & \textbf{485} &  \\
\bottomrule
\end{tabularx}
\end{minipage}

\end{document}